\documentclass[10pt,twocolumn,letterpaper]{article}

\usepackage{lovis}
\usepackage{booktabs}
\usepackage{multirow}
\usepackage{float}
\usepackage{placeins}
\usepackage{array}
\usepackage{colortbl}
\usepackage{tabularx}
\usepackage{amsthm}

\newcommand{\norm}{\operatorname{norm}}
\newcommand{\CE}{\mathrm{CE}}
\newcommand{\KL}{D_{\mathrm{KL}}}
\newcommand{\Lcal}{\mathcal{L}}
\newcommand{\adv}{\mathrm{adv}}
\newcommand{\etr}{\epsilon_{\mathrm{tr}}}
\newcommand{\method}{LoViS\xspace}
\newcommand{\methodtab}{\textbf{LoViS}\xspace}

\newtheoremstyle{finding}{4pt}{4pt}{\itshape}{}{\bfseries}{.}{.5em}{}
\theoremstyle{finding}
\newtheorem{finding}{Finding}
\AtEndPreamble{\crefname{finding}{Finding}{Findings}\Crefname{finding}{Finding}{Findings}}

\AtBeginDocument{\expandafter\def\expandafter\UrlBreaks\expandafter{\UrlBreaks\do0\do1\do2\do3\do4\do5\do6\do7\do8\do9\do a\do b\do c\do d\do e\do f}}

\newcolumntype{C}[1]{>{\centering\arraybackslash}p{#1}}
\newcolumntype{Y}{>{\centering\arraybackslash}X}
\newcolumntype{L}{>{\raggedright\arraybackslash}X}
\definecolor{ourrow}{RGB}{230,240,252}
\newcommand{\bestscore}[1]{{\bfseries\boldmath #1}}
\newcommand{\secondscore}[1]{#1}

\makeatletter
\g@addto@macro\normalsize{%
  \setlength{\abovedisplayskip}{5pt plus 2pt minus 2pt}%
  \setlength{\belowdisplayskip}{5pt plus 2pt minus 2pt}%
  \setlength{\abovedisplayshortskip}{2pt plus 2pt}%
  \setlength{\belowdisplayshortskip}{3pt plus 2pt minus 2pt}}
\makeatother

\definecolor{linkblue}{rgb}{0.21,0.49,0.74}
\usepackage[breaklinks,colorlinks,allcolors=linkblue]{hyperref}

\title{LoViS: Low-Resolution Adversarial Views with\\Full-Resolution Semantics for Robust CLIP}

\author{%
Wenxuan Wang\textsuperscript{1} \quad
Chenglei Wang\textsuperscript{1} \quad
Hanjie Wang\textsuperscript{2} \quad
Chenhao Pang\textsuperscript{1} \quad
Xuelin Qian\textsuperscript{1}\\[4pt]
{\normalsize \textsuperscript{1}Northwestern Polytechnical University, Xi'an, Shaanxi, China}\\
{\normalsize \textsuperscript{2}Hainan University, Haikou, Hainan, China}\\[4pt]
{\small\tt wxwang@nwpu.edu.cn, chengleiwang@mail.nwpu.edu.cn, 20233001472@hainanu.edu.cn,}\\
{\small\tt pangchenhao@mail.nwpu.edu.cn, xlqian@nwpu.edu.cn}
}

\hypersetup{pdftitle={LoViS: Low-Resolution Adversarial Views with Full-Resolution Semantics for Robust CLIP}}

\begin{document}
\maketitle
\begin{abstract}

Vision-language models such as CLIP recognize unseen categories zero-shot, yet small adversarial perturbations of the input image can break the image--text match and alter their predictions.
Adversarial fine-tuning improves CLIP's robustness by training its image encoder on perturbed images, but often compromises clean accuracy and zero-shot generalization.
We find that resolution plays two distinct roles in adversarial fine-tuning: low-resolution views benefit robustness learning, whereas full-resolution images provide more reliable semantic targets.
However, most existing methods use a single resolution for both the training inputs and the semantic targets.
We therefore propose \method, which separates the resolutions used for adversarial view construction and semantic supervision. \method randomly down-samples training images with probability 0.5, generates adversarial examples on the resulting views, and aligns the student's class- and word-level predictions with those of a frozen CLIP teacher on the original full-resolution images.
Experiments on 14 datasets show that \method achieves state-of-the-art clean accuracy and robust accuracy under PGD, CW, and AutoAttack.
\end{abstract}

\section{Introduction}
\label{sec:intro}

Large-scale image--text pre-training has advanced vision-language models (VLMs) in image recognition, image--text retrieval, and visual question answering.
CLIP aligns images with natural-language descriptions, learns transferable visual representations, and recognizes images zero-shot by their similarity to class prompts~\cite{radford2021clip}.
These models remain sensitive to adversarial perturbations: a small change to the input image can break the image--text match and alter the prediction~\cite{goodfellow2015fgsm,carlini2017cw,madry2018pgd}.
As VLMs are deployed more widely, this sensitivity becomes a reliability risk, and improving their adversarial robustness becomes important.

\begin{figure}[t]
  \centering
  \includegraphics[width=\linewidth]{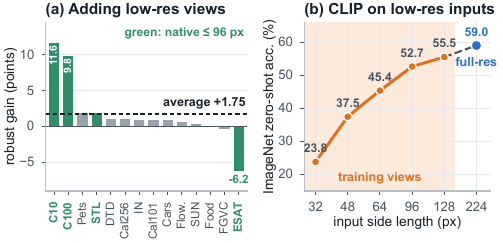}
  \caption{\textbf{Two roles of resolution in adversarial fine-tuning of CLIP.}
  (a) Training input: gain in PGD-100 robust accuracy from low-resolution training views.
  (b) Semantic target: zero-shot ImageNet accuracy of the original CLIP at the resolutions of the training views (32--128 pixels) and at 224 pixels.}
  \label{fig:teaser}
\end{figure}

Existing defenses purify the input, correct the representation, or train the model adversarially.
The first two process the perturbed image or adjust its features at inference to reduce the effect of the perturbation on image--text matching~\cite{xing2025ttc,trainingFreeZeroshot2025,sheng2025rtpt,wang2025tapt}, whereas adversarial training includes perturbed samples in parameter optimization, so that the model itself learns to resist perturbations~\cite{madry2018pgd}.
Building on adversarial training, one line of work constrains the consistency of predictions before and after perturbation and aligns clean and adversarial image--text representations across modalities to stabilize multimodal representations~\cite{gan2020villa,zhou2024mmcoa}.
Another line takes the original model as a semantic reference and constrains the features of perturbed images, the text-relevant attention responses, or the soft predictions, to reduce the semantic drift caused by adversarial optimization~\cite{schlarmann2024fare,wang2024pmg,yu2024tga,cui2026agft}.
These designs aim to ease the trade-off between clean accuracy and adversarial robustness~\cite{tsipras2019robustness,zhang2019trades}.
Most of them train at a single input resolution of 224$\times$224 and query the frozen model on the very images the student is trained on, so the roles of low- and full-resolution inputs have rarely been distinguished.

We therefore fine-tune the original CLIP adversarially, with its class predictions on clean images as targets, and examine the roles of low- and full-resolution inputs.
\textbf{(1) Low-resolution inputs benefit robustness.}
Training only on full-resolution images hardly covers perturbations of low-resolution inputs.
As shown in \cref{fig:teaser}a, adding randomly down-sampled views raises the average robust accuracy from 45.96\% to 47.71\%, and raises it by 11.6 and 9.8 points on CIFAR-10 and CIFAR-100.
\textbf{(2) Semantic targets require full-resolution inputs.}
As \cref{fig:teaser}b shows, the original CLIP itself loses much of its accuracy at low resolution, from 59.0\% at 224 pixels to 23.8\% at 32 pixels on ImageNet.
When the teacher computes its targets on the training views and every training image is down-sampled, these targets pass this fragility on to the student, costing 2.24 clean and 0.94 robust points compared with keeping half of the images at full resolution.
Resolution thus plays two roles in adversarial fine-tuning.
Low-resolution inputs change the visual statistics encountered during adversarial training and benefit robustness under diverse input conditions, whereas full-resolution inputs retain the discriminative details on which the pretrained model relies and provide reliable semantic targets.
These observations motivate decoupling the resolutions used for adversarial training and semantic target generation, allowing each to serve its respective role.

We therefore propose \method (\textbf{Lo}w-resolution adversarial \textbf{Vi}ews with full-resolution \textbf{S}emantics).
For robustness, \method trains on \emph{low-resolution adversarial views}: each training image is down-sampled with probability 0.5, and the adversarial examples are generated on the resulting views, so that adversarial training covers low-resolution inputs that full-resolution training hardly reaches.
For semantics, \method applies \emph{semantic consistency} on the full-resolution image: the frozen CLIP gives distributions over both the ImageNet classes and high-frequency words that cover broader visual concepts, and the student's predictions on the adversarial view are kept consistent with them.
The student thus learns from low-resolution inputs while its targets keep full-resolution semantics.

Our main contributions are:
\begin{enumerate}
\item We find that resolution plays different roles in robustness learning and semantic preservation during adversarial fine-tuning of CLIP: low-resolution inputs benefit robustness, whereas full-resolution inputs provide reliable semantic targets.
\item We propose \method, a resolution-decoupled framework that trains the student on low-resolution adversarial views and preserves semantics on full-resolution images through class- and word-level semantic consistency.
\item On 14 datasets, \method achieves state-of-the-art clean and robust accuracy under PGD, CW, and AutoAttack.
\end{enumerate}

\section{Related Work}
\label{sec:related}

\subsection{Adversarial Attacks on VLMs}
\label{sec:related:attacks}

CLIP matches image-text embeddings, permitting attacks on either or both modalities. White-box attacks use model parameters or gradients: FGSM and PGD construct gradient-based perturbations, C\&W casts attack generation as optimization~\cite{carlini2017cw,goodfellow2015fgsm,madry2018pgd}. TMM jointly optimizes image-text perturbations for unseen-VLP transfer~\cite{wang2024tmm}, while TTA learns input transformations and uses integrated gradients to reduce surrogate dependence~\cite{li2026tta}. Universal attacks reuse perturbations across inputs: ETU combines global and local objectives~\cite{zhang2024etu}, X-Transfer dynamically selects surrogates for universal CLIP perturbations~\cite{huang2025xtransfer}, and AnyAttack uses self-supervision for targeted VLM attacks~\cite{zhang2025anyattack}. Adversarial training counters these attacks by optimizing with adversarial examples; \method fine-tunes the CLIP image encoder against white-box $\ell_\infty$ attacks.

\subsection{Adversarial Robustness of CLIP}
\label{sec:related:robust}

Adversarial training improves classifier robustness on its training classes and distribution~\cite{madry2018pgd,zhang2019trades,wang2020mart}. Later work adapts it to optimization states or examples via reinforcement-learning-based attack strategies~\cite{chhipa2025astra}, adaptive step sizes in large-scale training~\cite{wu2025scaling}, local perturbation-region objectives~\cite{zhang2025atpr}, or semantically related-class perturbations~\cite{yang2025gfn}. For CLIP, test-time defenses purify inputs or adapt prompts/features with unlabeled data~\cite{xing2025ttc,trainingFreeZeroshot2025,sheng2025rtpt,wang2025tapt}; AToP combines random input transforms with an adversarially fine-tuned purifier~\cite{lin2024atop}, while adversarial prompt tuning learns robust text prompts~\cite{li2024apt}. Adversarial image-encoder fine-tuning boosts task robustness but may erode zero-shot recognition of unseen classes and domains.

\subsection{Zero-Shot Adversarial Robustness}
\label{sec:related:semantic}

TeCoA formulates zero-shot adversarial robustness by fine-tuning CLIP on ImageNet and evaluating attacks on unseen datasets using dataset-specific class names~\cite{mao2023tecoa}; later methods preserve pretrained semantics during fine-tuning. FARE anchors perturbed-image embeddings to original CLIP features~\cite{schlarmann2024fare}, while PMG-AFT adds a pretrained-model-guided branch~\cite{wang2024pmg}. AlignCLIP shares learnable parameters between image and text encoders and regularizes intra-modal separation~\cite{eslami2025alignclip}; COLA projects adversarial image features onto the class-text subspace and applies optimal transport to augmented views~\cite{zhu2025cola}; TGA-ZSR matches text-guided attention between clean and adversarial inputs~\cite{yu2024tga}; and AGFT aligns adversarial features with original CLIP's soft predictions~\cite{cui2026agft}. Most of these methods preserve semantics and learn robustness at one resolution; \method learns robustness from low-resolution views using semantic targets from the full-resolution image.

\section{Resolution in Adversarial Training}
\label{sec:setup}

\begin{figure*}[t]
  \centering
  \includegraphics[width=\textwidth]{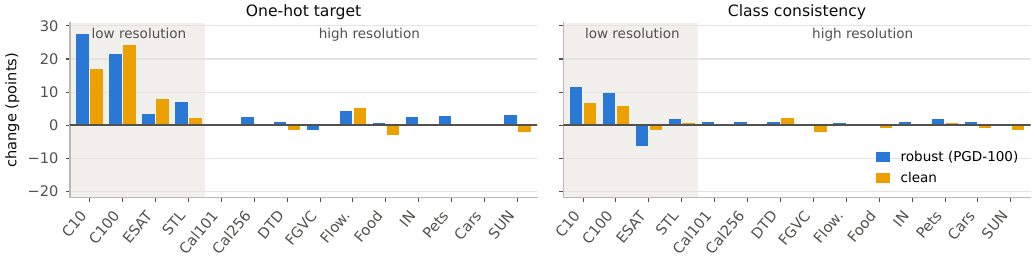}
  \caption{\textbf{Effect of low-resolution training views.}
  Changes in PGD-100 robust and clean accuracy after adding low-resolution views, using one-hot labels (left) or the frozen CLIP's class distribution (right) as targets.
  Shading marks the four datasets with native images of at most 96 pixels.}
  \label{fig:perdomain}
\end{figure*}

Image resolution affects both the inputs on which the student learns robustness and the semantic targets provided by the pretrained model.
We first formulate adversarial fine-tuning with a frozen reference model and then examine the resolutions of training views and semantic targets to understand their effects on clean accuracy and robustness.

\subsection{Problem Formulation}
\label{sec:formulation}

Let $f_0$ be the frozen pretrained CLIP image encoder, $f_\theta$ the student initialized from $f_0$, and $h$ the frozen text encoder.
For $C$ class names, the text prototypes
$t_i=\norm\big(h(\text{``This is a photo of a }c_i\text{''})\big)$
form the rows of $T\in\mathbb{R}^{C\times d}$, where $d$ is the embedding dimension and $\norm$ denotes $\ell_2$ normalization.
An image embedding $u$ is classified using logits $\phi_s(u;T)=sT\norm(u)$ with scale $s$.
We train on ImageNet and perform zero-shot evaluation using each dataset's own class names, under pixel-space $\ell_\infty$ perturbations of radius $\epsilon=1/255$.

Our baseline is standard adversarial training with ImageNet labels~\cite{madry2018pgd,mao2023tecoa}.
For a class target distribution $\pi$, the classification loss is
\begin{equation}
  \Lcal_{\mathrm{cls}}(x^{\adv};\pi)
  =\CE\big(
    \pi,\,
    \mathrm{softmax}(\phi_s(f_\theta(x^{\adv});T))
  \big).
  \label{eq:lcls}
\end{equation}
The cross-entropy is $\CE(a,b)=-\sum_i a_i\log b_i$, and the baseline uses the one-hot label $\pi=e_y$.
From a uniformly random start in $\mathcal{B}_{\etr}(x)$, $K$-step PGD maximizes this loss~\cite{madry2018pgd}:
\begin{equation}
  x^{j+1}
  =\Pi_{\mathcal{B}_{\etr}(x)\cap[0,1]^n}
  \left[
    x^j+\alpha\,\mathrm{sign}
    \left(\nabla_{x^j}\Lcal_{\mathrm{cls}}(x^j;\pi)\right)
  \right],
  \label{eq:pgd}
\end{equation}
where $j$ indexes attack steps, $\alpha$ is the step size, and the projection enforces the radius $\etr$ and valid pixel range.

\subsection{Empirical Analysis}
\label{sec:pilot}

We examine the effects of lowering the training-view resolution and changing the source of semantic targets.
A low-resolution view $\mathcal D(x)$ down-samples an image, up-samples it back to the model's input size, and randomly converts it to grayscale; it replaces the original image with probability $\rho$, and \cref{eq:views} gives its exact form.
Since one-hot labels do not depend on resolution, we also use the frozen CLIP's class distribution
$p_0(\cdot)=\mathrm{softmax}(\phi_{\tau_0}(f_0(\cdot);T))$
to examine how input resolution affects semantic guidance, with $\tau_0$ denoting the teacher scale.
All experiments train CLIP ViT-B/32 on ImageNet and evaluate it on 14 datasets; settings are given in \cref{sec:exp_setup}.

\begin{figure}[t]
  \centering
  \includegraphics[width=\linewidth]{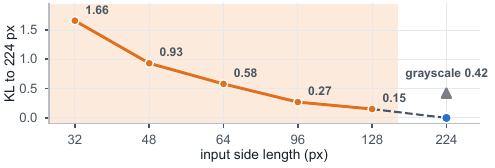}
  \caption{\textbf{Effect of input resolution on teacher predictions.}
  The KL divergence $\KL\big(p_0(x)\,\|\,p_0(\mathcal D(x))\big)$ between the original CLIP's class distributions on full-resolution images and down-sampled views, averaged over the ImageNet validation set.
  The shaded region indicates the resolution range used for training views.}
  \label{fig:kl}
\end{figure}

\begin{figure*}[t]
  \centering
  \includegraphics[width=\textwidth]{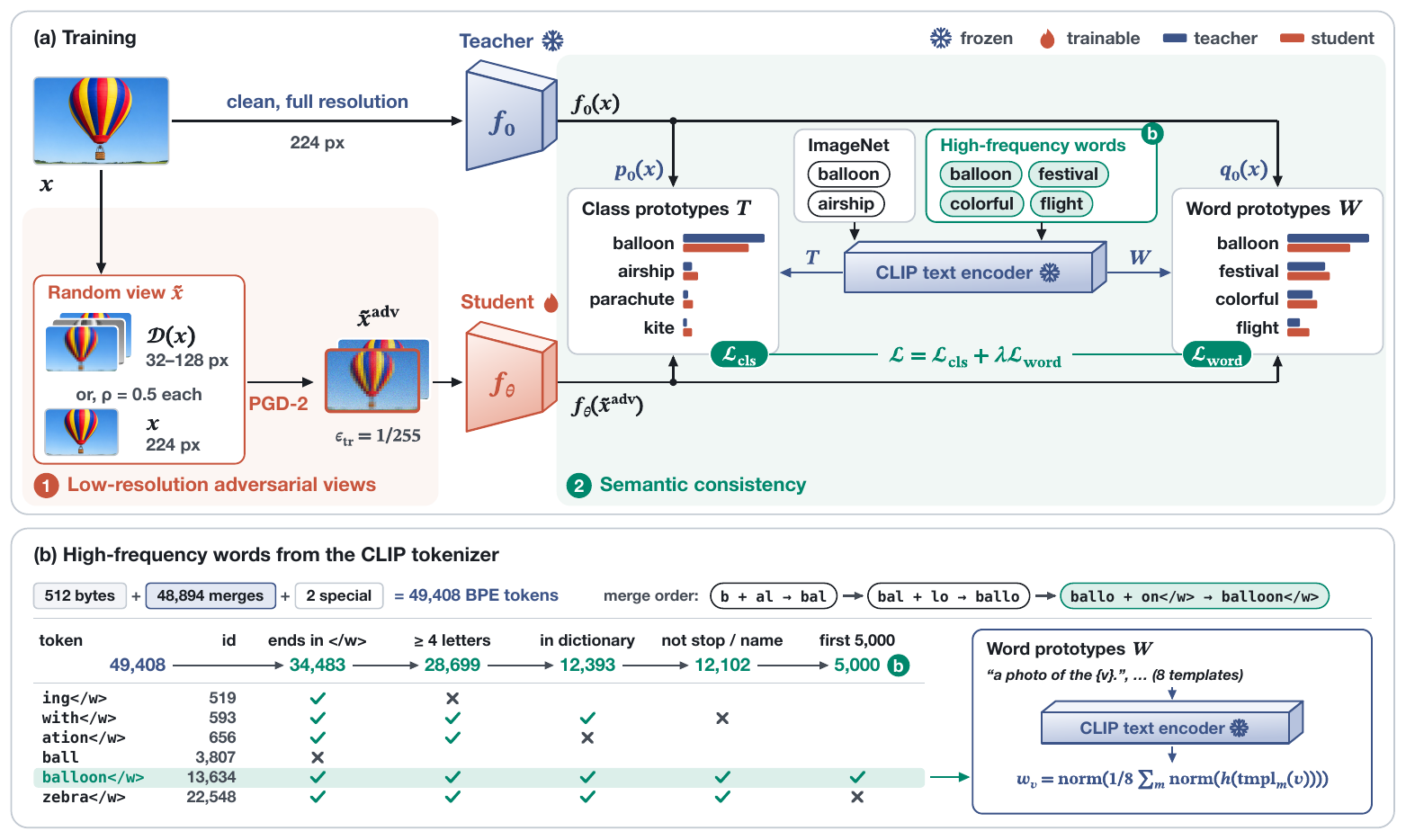}
  \caption{\textbf{Overview of \method.}
  (a) Each image is converted to a low-resolution view with probability 0.5 and otherwise kept at full resolution, before two-step PGD generates an adversarial example.
  The frozen teacher predicts class and word distributions on the full-resolution image to supervise the student on the adversarial view.
  (b) We select 5,000 high-frequency English words from the CLIP vocabulary.
  Each word is encoded under eight prompt templates; the normalized embeddings are averaged and normalized again to obtain its prototype.}
  \label{fig:framework}
\end{figure*}

\begin{finding}
\label{find:views}
Low-resolution inputs benefit robustness.
\end{finding}
To determine whether the benefit depends on the target type, we compare training with one-hot labels and teacher class distributions.
With one-hot labels, adding low-resolution views raises average PGD-100 robust accuracy from 35.47\% to 40.85\%, AutoAttack robust accuracy from 35.04\% to 40.45\%, and clean accuracy from 49.82\% to 53.44\%.
As shown in \cref{fig:perdomain}, robust gains concentrate on CIFAR-10 and CIFAR-100, at 27.6 and 21.6 points.

With teacher class distributions, average PGD-100 robust accuracy rises from 45.96\% to 47.71\%, and clean accuracy increases by 0.65 points.
Robust accuracy improves by 11.6 points on CIFAR-10 and 9.8 on CIFAR-100.
Low-resolution views improve robustness under both target types by extending the coverage of full-resolution training.

\begin{finding}
\label{find:target}
Full-resolution inputs provide more reliable semantic targets.
\end{finding}
To examine whether down-sampling all images harms clean recognition, we compare $\rho=1$ with $\rho=0.5$.
With one-hot targets, retaining half of the images at full resolution raises average clean accuracy by 2.3 points, including gains of 6.7 on Food-101, 5.1 on SUN397, and 4.0 on EuroSAT.
Average robust accuracy also rises, by 0.77 points under PGD-100 and 0.73 under AutoAttack, with a 2.4-point gain on ImageNet.
Down-sampling every image thus costs both clean and robust accuracy, with a larger loss in clean accuracy.

With teacher class distributions, resolution also affects supervision if the teacher computes $p_0$ directly on the training view.
We examine this effect by measuring changes in the original CLIP's predictions across input resolutions.
CLIP's zero-shot accuracy declines as input resolution decreases~\cite{pathak2025lr0fm}.
Beyond \cref{fig:teaser}b, its accuracy on grayscale images falls to 48.8\%.
\Cref{fig:kl} further shows that the KL divergence from predictions at 224 pixels increases from 0.15 at 128 pixels to 1.66 at 32 pixels, indicating that down-sampling also changes the semantic information of the teacher.
For a model whose teacher targets are computed on the training view, down-sampling every image costs 2.24 clean and 0.94 robust points.
These results show that low-resolution views improve robustness, while full-resolution images provide more reliable semantic targets.
\section{Method}
\label{sec:method}

The analysis in \cref{sec:pilot} shows that low-resolution inputs benefit robustness learning, whereas reliable semantic targets require full-resolution inputs.
\method therefore decouples the two roles of resolution, as illustrated in \cref{fig:framework}: the student learns on low-resolution adversarial views, and the frozen teacher provides class and word distributions on the full-resolution image.
It learns robust representations under different visual conditions while preserving relationships among classes and broader concepts.

\subsection{Low-Resolution Adversarial Views}
\label{sec:views}

\Cref{find:views} shows that low-resolution views cover inputs rarely encountered during full-resolution training, while \cref{find:target} shows that down-sampling every image removes details needed for clean recognition and semantic supervision.
We therefore mix full- and low-resolution views, introducing resolution and color variation to broaden the input conditions covered by adversarial training.

For a training image $x$, we construct the low-resolution view $\mathcal D(x)$ with probability $\rho=0.5$ and otherwise retain the original:
\begin{equation}
  \tilde x=
  \begin{cases}
    \mathcal D(x)=\mathcal G_g\bigl(\mathcal U_{224}(\mathcal S_r(x))\bigr),
      & b=1,\\
    x, & b=0.
  \end{cases}
  \label{eq:views}
\end{equation}
The indicator $b\sim\mathrm{Bernoulli}(\rho)$ selects the transformation, and the side length $r$ is drawn uniformly from $\{32,48,64,96,128\}$.
The operators $\mathcal S_r$ and $\mathcal U_{224}$ down-sample the image to side length $r$ and up-sample it back to 224 pixels.
With $g\sim\mathrm{Bernoulli}(0.3)$, $\mathcal G_g$ converts the image to grayscale when $g=1$.

We then generate $\tilde x^{\adv}$ by applying the two-step PGD attack of \cref{eq:pgd} to $\tilde x$.
Low-resolution adversarial views expose the model to perturbations under different visual conditions, while full-resolution samples retain detailed inputs, reducing dependence on a single training resolution.

\subsection{Semantic Consistency}
\label{sec:anchor}

\begin{figure}[!tb]
  \centering
  \includegraphics[width=\linewidth]{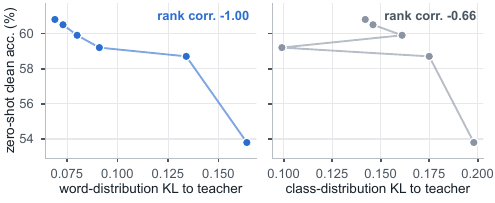}
  \caption{\textbf{Agreement with the teacher \vs zero-shot accuracy.}
  Each point is one of six fine-tuned models, placed by its KL divergence to the teacher on 1,024 ImageNet training images and its average clean accuracy on the 13 zero-shot datasets; lines connect the models in order of accuracy.}
  \label{fig:word_transfer}
\end{figure}

As training views broaden the input conditions, supervision should preserve semantic relationships across these inputs.
One-hot labels specify a single class but express neither similarities among classes nor concepts beyond the source label space.
To use the class relationships and conceptual information in pretrained CLIP, we supervise the student's adversarial predictions with the frozen teacher's class and word distributions on the full-resolution images.

\noindent\textbf{Class consistency.}
To preserve relationships among source classes, we replace the baseline's one-hot label with the teacher distribution $p_0(x)$ on the full-resolution image.
This gives the class loss
$\Lcal_{\mathrm{cls}}(\tilde x^{\adv};p_0(x))$
defined in \cref{eq:lcls}.
The student learns to recognize the target class while retaining the teacher's assessment of its similarity to other classes.

\noindent\textbf{High-frequency-word consistency.}
Class supervision remains confined to the 1,000 ImageNet classes, leaving relationships between images and other concepts free to drift during training.
We introduce word distributions to preserve this information and extend semantic constraints beyond the source classes.

Words are drawn directly from the CLIP tokenizer in merge order, which roughly reflects token frequency in the tokenizer's training text.
We retain whole English dictionary words containing at least four letters, remove stop words and personal names, and select the first 5,000 without using evaluation data.
For each word $v$, the frozen text encoder $h$ encodes eight prompt templates $\mathrm{tmpl}_1,\dots,\mathrm{tmpl}_8$, and the normalized embeddings are averaged and normalized again:
\begin{equation}
  w_v=\norm\Big(
    \frac{1}{8}\sum_{m=1}^{8}
    \norm\big(h(\mathrm{tmpl}_m(v))\big)
  \Big).
  \label{eq:wordproto}
\end{equation}
These prototypes form the rows of $W\in\mathbb R^{5000\times d}$, just as the class prototypes $t_i$ form the rows of $T$.
The teacher's word distribution on the full-resolution image is
$q_0(x)=\mathrm{softmax}(\phi_{\tau_w}(f_0(x);W))$,
which the student matches on the adversarial view:
\begin{equation}
  \Lcal_{\mathrm{word}}
  =\CE\big(
    q_0(x),\,
    \mathrm{softmax}(\phi_s(f_\theta(\tilde x^{\adv});W))
  \big),
  \label{eq:word}
\end{equation}
where $\tau_w$ is the teacher scale for the word distribution.
Both losses act on the same adversarial view, giving the total objective
\begin{equation}
  \Lcal
  =\Lcal_{\mathrm{cls}}(\tilde x^{\adv};p_0(x))
  +\lambda\Lcal_{\mathrm{word}},
  \qquad \lambda=1.
  \label{eq:total}
\end{equation}
Class and word targets preserve relationships within the source classes and across broader concepts, respectively.
All targets come from the frozen teacher, so training uses ImageNet class names but no image labels, and both teacher distributions come from a single forward pass per image.

\subsection{What Views Add and What Targets Preserve}
\label{sec:design}

Training views determine which inputs the model encounters, while semantic consistency determines which information it preserves when resisting perturbations.
We examine the distribution shift introduced by the views and the constraints supplied by class and word distributions.

\noindent\textbf{View transformations and distribution shift.}
Low-resolution views change the relationship between image content and adversarial perturbations.
After an image is down-sampled to side length $r$ and up-sampled to 224 pixels, its content is limited by the low-resolution frequency band, whereas the perturbation in \cref{eq:pgd} can use the full band.
Full-resolution training lacks such inputs, on which the original CLIP also loses accuracy, as shown in \cref{fig:teaser}b.
Random down-sampling exposes the model to adversarial examples under these conditions, while the teacher's targets always come from the full-resolution image.
The views therefore change only the input of the student and leave its targets unchanged, which is the decoupling that \cref{tab:res2x2} tests.
Grayscale conversion introduces variation in color information.
Removing color reduces the original CLIP's ImageNet accuracy by 10.2 points, so this information loss also affects~recognition.

\noindent\textbf{Class distributions and semantic relationships.}
As training inputs become more varied, supervision should avoid unnecessarily restricting the pretrained representation.
One-hot labels require recognition of the target class alone, whereas teacher distributions retain similarities among classes.
Let $z=\norm(f_\theta(\tilde x^{\adv}))$ be the normalized student embedding and $\hat p=\mathrm{softmax}(sTz)$ its class prediction.
The classification gradient is
\begin{equation}
  \begin{aligned}
    \nabla_z\Lcal_{\mathrm{cls}}
    &=sT^\top(\hat p-\pi)\\
    &=s\left(
      \sum_i\hat p_i t_i-\sum_i\pi_i t_i
    \right).
  \end{aligned}
  \label{eq:grad}
\end{equation}
Gradient descent moves $z$ along $\sum_i(\pi_i-\hat p_i)t_i$, toward prototypes whose target probability exceeds the student's prediction and away from those assigned too much probability.
With a one-hot target $\pi=e_y$, every class other than $y$ has zero target probability, so any probability assigned to it is suppressed, even for classes semantically close to $y$.
With $\pi=p_0(x)$, the student can preserve these relationships, and the gradient vanishes when its predictions match the teacher's.

Replacing one-hot labels with class consistency improves average clean and robust accuracy by 10.93 and 10.90 points, as \cref{tab:ablation} shows, supporting the preservation of the teacher's class relationships to reduce overfitting to source classes.

\noindent\textbf{Word distributions and semantic preservation.}
Class consistency preserves relationships within the ImageNet classes, while word consistency extends the constraint to broader concepts.
Its gradient is
$\nabla_z\Lcal_{\mathrm{word}}=sW^\top(\hat q-q_0(x))$,
where $\hat q$ is the student's word prediction.
Like the class loss, it constrains the image embedding by matching the teacher distribution, but the additional prototypes preserve relationships with concepts not directly named by the source classes.

To examine whether these relationships are associated with transfer performance, we compare six configurations differing in optimizer, training length, and word consistency.
On the same 1,024 ImageNet training images, we measure the KL divergence between each model and the teacher for both class and word distributions.
As shown in \cref{fig:word_transfer}, word divergence decreases from 0.164 to 0.069 as average clean accuracy on the 13 zero-shot datasets rises from 53.8\% to 60.8\%, while class divergence does not follow the same order: the 10-epoch model without word consistency has the lowest class divergence but not the highest accuracy, so the line in the right panel turns back.
This suggests that source-class distributions alone do not capture all transfer-relevant information, and word distributions provide additional constraints on broader semantic relationships.
\section{Experiments}
\label{sec:experiments}

\subsection{Experimental Setup}
\label{sec:exp_setup}

\noindent\textbf{Datasets and protocol.}
Following the evaluation setting of AGFT~\cite{cui2026agft}, we train on ImageNet-1K~\cite{deng2009imagenet} and evaluate on ImageNet and 13 zero-shot datasets:
Caltech-101~\cite{feifei2004caltech}, Caltech-256~\cite{griffin2007caltech256}, CIFAR-10 and CIFAR-100~\cite{krizhevsky2009cifar}, DTD~\cite{cimpoi2014dtd}, EuroSAT~\cite{helber2019eurosat}, FGVC-Aircraft~\cite{maji2013aircraft}, Flowers-102~\cite{nilsback2008flowers}, Food-101~\cite{bossard2014food}, Oxford-IIIT Pets~\cite{parkhi2012pets}, Stanford Cars~\cite{krause2013cars}, STL-10~\cite{coates2011stl}, and SUN397~\cite{xiao2010sun}.
We use a fixed 10\% subset of each test split, at most 1,000 images for SUN397 and 20,261 in total, and CLIP's official class names~\cite{radford2021clip} with the prompt ``This is a photo of a \{class\}''.

\noindent\textbf{Training configuration.}
All methods fine-tune the image encoder of CLIP ViT-B/32~\cite{radford2021clip} for 10 epochs, or 100,000 steps, with the text encoder frozen, using AdamW with learning rate $10^{-5}$, 500 warm-up steps, cosine decay, weight decay $10^{-4}$, and batch size 128.
All models are trained on four NVIDIA RTX 4090 GPUs, one model per GPU.
Unless stated otherwise, training and test radii are $\epsilon=1/255$, and $\tau_0=50$, $s=180$, $\tau_w=50$, and $\lambda=1$; the remaining settings are in the appendix.
The teacher and word prototypes are used only during training.

\noindent\textbf{Baselines.}
We compare with PMG-AFT~\cite{wang2024pmg} and TGA-ZSR~\cite{yu2024tga}, using the PGD-20 results reported by AGFT, whose authors retrained them on ImageNet at $\epsilon=1/255$.
We retrain TeCoA~\cite{mao2023tecoa}, which uses one-hot labels, and AGFT~\cite{cui2026agft}, which uses the frozen CLIP's class distribution as the target and releases no weights, with the same data, optimizer, schedule, and evaluation as \method.

\noindent\textbf{Metrics.}
We report top-1 clean accuracy and robust accuracy under untargeted $\ell_\infty$ attacks, averaged over the 14 datasets.
The main attack is PGD-100 with step size $1/255$; we also use PGD-100 with step size $0.25/255$ (PGD-s), PGD-100 with the CW margin loss~\cite{carlini2017cw}, and AutoAttack (AA)~\cite{croce2020autoattack} with APGD-CE and APGD-DLR on at most 500 images per dataset, following the code of AGFT and TGA-ZSR.

\subsection{Main Results}
\label{sec:main_results}

\begin{table*}[t]
  \centering
  \footnotesize
  \setlength{\tabcolsep}{2.0pt}
  \caption{\textbf{Robust and clean accuracy (\%) on ImageNet and 13 zero-shot datasets.}
  PMG-AFT and TGA-ZSR are PGD-20 results reported by AGFT~\cite{cui2026agft}; the other methods are trained in our pipeline and evaluated with PGD-100.
  Best in bold.}
  \label{tab:main}
  \begin{tabularx}{\textwidth}{lYYYYYYYYYYYYYYY}
    \toprule
    Method & Cal101 & Cal256 & C10 & C100 & DTD & ESAT & FGVC & Flow. & Food & IN & Pets & Cars & STL & SUN & \textbf{Avg.} \\
    \midrule
    \multicolumn{16}{l}{\emph{Robust accuracy (PGD)}} \\
    CLIP & 21.27 & 11.69 & 10.31 & 4.69 & 2.55 & 0.02 & 0.00 & 1.00 & 4.06 & 1.13 & 2.37 & 0.21 & 33.10 & 1.08 & 6.68 \\
    PMG-AFT & 77.78 & 63.15 & \secondscore{65.93} & \secondscore{39.41} & \bestscore{26.70} & \bestscore{15.05} & \bestscore{5.93} & \bestscore{33.36} & 39.37 & 35.05 & 65.34 & 20.33 & 86.31 & 32.21 & 43.28 \\
    TGA-ZSR & 71.67 & 64.06 & 63.30 & 36.79 & 22.07 & 13.95 & 4.85 & 27.26 & 28.81 & \secondscore{52.80} & 65.12 & 14.78 & 85.01 & 31.12 & 41.54 \\
    \cmidrule(lr){1-16}
    TeCoA & 67.74 & 57.50 & 48.40 & 26.30 & 12.23 & 10.52 & 3.00 & 14.47 & 23.80 & \bestscore{55.46} & 62.13 & 11.69 & 79.00 & 24.30 & 35.47 \\
    AGFT & \secondscore{78.92} & \secondscore{69.19} & 64.80 & 38.30 & \secondscore{23.40} & 13.41 & \secondscore{5.71} & \secondscore{31.06} & \bestscore{45.50} & 47.12 & \secondscore{71.39} & \secondscore{29.35} & \secondscore{87.12} & \secondscore{38.10} & \secondscore{45.96} \\
    \rowcolor{ourrow}
    \methodtab & \bestscore{80.07} & \bestscore{69.65} & \bestscore{76.90} & \bestscore{59.50} & \secondscore{23.40} & \secondscore{14.07} & 5.11 & \secondscore{31.06} & \secondscore{44.55} & 47.96 & \bestscore{73.30} & \bestscore{29.48} & \bestscore{89.25} & \bestscore{38.40} & \bestscore{48.76} \\
    \midrule
    \multicolumn{16}{l}{\emph{Clean accuracy}} \\
    CLIP & 92.03 & 82.81 & 87.19 & 61.15 & 41.17 & 45.40 & 19.25 & 65.34 & 83.61 & 59.53 & 87.32 & 54.10 & 96.89 & 59.01 & 66.77 \\
    PMG-AFT & \bestscore{90.25} & 78.33 & 83.24 & 57.26 & \secondscore{35.42} & \bestscore{25.93} & \bestscore{13.97} & \bestscore{52.79} & \bestscore{70.03} & 53.57 & \secondscore{82.58} & 42.21 & 94.73 & \bestscore{53.96} & 59.59 \\
    TGA-ZSR & 81.70 & 77.45 & 81.18 & 53.45 & 31.70 & 24.81 & 9.98 & 44.19 & 51.31 & \secondscore{70.96} & 79.91 & 29.34 & 93.52 & 50.10 & 55.69 \\
    \cmidrule(lr){1-16}
    TeCoA & 78.57 & 71.64 & 74.70 & 45.70 & 22.87 & 18.74 & 5.11 & 26.99 & 46.18 & \bestscore{72.16} & 76.57 & 22.26 & 91.75 & 44.30 & 49.82 \\
    AGFT & \secondscore{86.18} & \secondscore{79.91} & \secondscore{84.50} & \secondscore{60.10} & 30.85 & 22.22 & \secondscore{13.21} & \secondscore{47.48} & \secondscore{69.43} & 60.30 & \bestscore{85.29} & \bestscore{46.77} & \secondscore{96.25} & \secondscore{53.80} & \secondscore{59.73} \\
    \rowcolor{ourrow}
    \methodtab & 85.94 & \bestscore{80.04} & \bestscore{93.50} & \bestscore{79.40} & \bestscore{36.70} & \secondscore{25.56} & 10.21 & 45.20 & 69.31 & 60.08 & \bestscore{85.29} & \secondscore{45.90} & \bestscore{96.50} & 51.60 & \bestscore{61.80} \\
    \bottomrule
  \end{tabularx}
\end{table*}

\noindent\textbf{Zero-shot robustness and clean accuracy.}
We first examine whether decoupling the two roles of resolution improves robustness while retaining recognition ability.
In \cref{tab:main}, \method reaches 48.76\% average robust accuracy and 61.80\% average clean accuracy, the highest among adversarially fine-tuned models.
Over two random seeds, it obtains $61.99\pm0.27$ clean, $48.87\pm0.15$ PGD-100, $44.87\pm0.02$ CW, and $44.77\pm0.05$ AutoAttack accuracy (mean $\pm$ standard deviation).
It exceeds AGFT, trained in the same pipeline, by 2.80 robust and 2.07 clean points and improves robust accuracy on 10 datasets while matching it on two.
PMG-AFT and TGA-ZSR, although evaluated with the weaker PGD-20, remain at least 5.48 robust and 2.21 clean points lower.
The largest gains are on the $32\times32$ images of CIFAR-10 and CIFAR-100, 12.10 and 21.20 robust points and 9.00 and 19.30 clean points, consistent with low-resolution views broadening the training inputs.
Clean accuracy also rises on DTD and EuroSAT, by 5.85 and 3.34 points, suggesting that class and word constraints preserve useful semantic relationships despite view variation.

\begin{table}[t]
  \centering
  \footnotesize
  \setlength{\tabcolsep}{2.4pt}
  \caption{\textbf{Larger test radii and stronger attacks.}
  Radii 2 and 3 average over 15 datasets including PCAM, as reported by AGFT~\cite{cui2026agft}; the first two rows use PGD-20.}
  \label{tab:budget}
  \begin{tabularx}{\columnwidth}{l|YYY|YY}
    \toprule
    & \multicolumn{3}{c|}{PGD, test radius}
    & \multicolumn{2}{c}{$\epsilon=1/255$} \\
    Method & $1/255$ & $2/255$ & $3/255$ & CW & AA \\
    \midrule
    PMG-AFT & 43.28 & 25.15 & 13.63 & 42.10 & 41.58 \\
    TGA-ZSR & 41.54 & 26.61 & 16.15 & 40.95 & 40.53 \\
    \midrule
    TeCoA & 35.47 & 23.28 & 12.68 & 35.35 & 35.04 \\
    AGFT & 45.96 & 30.90 & 17.16 & 42.51 & 42.17 \\
    \rowcolor{ourrow}
    \methodtab & \bestscore{48.76} & \bestscore{32.00} & \bestscore{18.09} & \bestscore{44.89} & \bestscore{44.81} \\
    \bottomrule
  \end{tabularx}
\end{table}

\noindent\textbf{Larger radii and stronger attacks.}
To test whether the gains depend on the main evaluation configuration, \cref{tab:budget} varies the attack; it shows that \method outperforms AGFT and the reported baselines at every test radius and under CW and AutoAttack, exceeding AGFT by 2.64 AutoAttack points.
PGD-s gives 48.74\%, nearly the same as PGD-100, and CW keeps a 2.38-point advantage over AGFT, providing evidence against gradient masking.

\begin{table}[t]
  \centering
  \footnotesize
  \setlength{\tabcolsep}{3pt}
  \caption{\textbf{Other training radii, a distribution shift, and another backbone.}
  ImageNet-Sketch uses 10\% of its test set; training and test radii are equal, and ViT-B/16 is trained for one epoch.}
  \label{tab:settings}
  \begin{tabularx}{\columnwidth}{l@{\hspace{8pt}}L|YYYY}
    \toprule
    Setting & Method & Clean & PGD & CW & AA \\
    \midrule
    & AGFT & 55.75 & 37.11 & 33.81 & 33.06 \\
    \rowcolor{ourrow}
    \cellcolor{white}\multirow{-2}{*}{$\epsilon=2/255$}
      & \methodtab & \bestscore{57.40} & \bestscore{39.84} & \bestscore{36.00} & \bestscore{36.01} \\
    \midrule
    & AGFT & 48.53 & 25.69 & 22.30 & 21.28 \\
    \rowcolor{ourrow}
    \cellcolor{white}\multirow{-2}{*}{$\epsilon=4/255$}
      & \methodtab & \bestscore{50.63} & \bestscore{28.29} & \bestscore{24.46} & \bestscore{23.72} \\
    \midrule
    & AGFT & 37.71 & 29.16 & 26.12 & 25.76 \\
    \rowcolor{ourrow}
    \cellcolor{white}\multirow{-2}{*}{ImageNet-Sketch}
      & \methodtab & \bestscore{38.89} & \bestscore{30.58} & \bestscore{27.33} & \bestscore{27.18} \\
    \midrule
    & AGFT & 59.80 & 44.61 & 40.94 & 40.54 \\
    \rowcolor{ourrow}
    \cellcolor{white}\multirow{-2}{*}{ViT-B/16}
      & \methodtab & \bestscore{62.84} & \bestscore{47.88} & \bestscore{43.63} & \bestscore{43.46} \\
    \bottomrule
  \end{tabularx}
\end{table}

\noindent\textbf{Other training conditions and distribution shift.}
To examine dependence on the perturbation budget, image style, and encoder, \cref{tab:settings} varies these conditions.
\method exceeds AGFT in every setting and metric.
When trained and tested at $2/255$ and $4/255$, it improves AutoAttack accuracy by 2.95 and 2.44 points and clean accuracy by 1.65 and 2.10 points.
On ImageNet-Sketch~\cite{wang2019imagenetsketch}, which depicts ImageNet classes as drawings, it improves AutoAttack, CW, and clean accuracy by 1.42, 1.21, and 1.18 points, and with ViT-B/16 it improves clean, PGD, CW, and AutoAttack accuracy by 3.04, 3.27, 2.69, and 2.92 points.
The gains of \method therefore extend beyond the default setting.

\subsection{Ablation Study}
\label{sec:ablations}

\begin{table}[t]
  \centering
  \footnotesize
  \setlength{\tabcolsep}{2.4pt}
  \newcommand{\up}[1]{\,\textcolor{black!50}{\scriptsize +#1}}
  \newcommand{\dn}[1]{\,\textcolor{black!50}{\scriptsize $-$#1}}
  \caption{\textbf{Component contributions.}
  Robust accuracy is under PGD-100, and class consistency uses teacher scale $\tau_0=50$; gray numbers are changes relative to the first row of each block.}
  \label{tab:ablation}
  \begin{tabularx}{\columnwidth}{lYY|@{\hspace{6pt}}LL}
    \toprule
    Target & Views & Words & Clean & Robust \\
    \midrule
    One-hot (TeCoA) & & & 49.82 & 35.47 \\
    One-hot & $\checkmark$ & & 53.44\up{3.62} & 40.85\up{5.38} \\
    \midrule
    Class consistency & & & 60.75 & 46.37 \\
    Class consistency & $\checkmark$ & & 60.98\up{0.23} & 48.34\up{1.97} \\
    Class consistency & & $\checkmark$ & 61.49\up{0.74} & 46.48\up{0.11} \\
    \rowcolor{ourrow}
    Class consistency & $\checkmark$ & $\checkmark$
      & \bestscore{61.80}\up{1.05} & \bestscore{48.76}\up{2.39} \\
    \bottomrule
  \end{tabularx}
\end{table}

\noindent\textbf{Component contributions.}
To distinguish the effects of supervision and training views, \cref{tab:ablation} adds views and word consistency under one-hot and class-consistency targets.
Replacing one-hot labels with the teacher's class distribution, which retains similarities among classes, gives the largest gain, 10.93 clean and 10.90 robust points.
Low-resolution views raise robust accuracy under every target, by 5.38, 1.97, and 2.28 points, without lowering clean accuracy, whereas word consistency mainly adds clean accuracy, 0.74 points without views and 0.82 with views.
The benefit of views is therefore not tied to a single supervision scheme.
Together, views and words improve class consistency by 1.05 clean and 2.39 robust points, separating the roles of broadening training inputs and preserving conceptual relationships.

\begin{table}[t]
  \centering
  \footnotesize
  \setlength{\tabcolsep}{3pt}
  \caption{\textbf{Share of low-resolution views.}
  Accuracy of \method for view probability $\rho$; PGD-s uses step size $0.25/255$.}
  \label{tab:rho}
  \begin{tabularx}{\columnwidth}{c|YYYYY}
    \toprule
    $\rho$ & Clean & PGD-100 & PGD-s & CW & AA \\
    \midrule
    0 & 61.49 & 46.48 & 46.49 & 41.95 & 41.82 \\
    \rowcolor{ourrow}
    0.5 & \bestscore{61.80} & \bestscore{48.76} & \bestscore{48.74} & \bestscore{44.89} & \bestscore{44.81} \\
    1 & 58.55 & 46.48 & 46.48 & 43.37 & 43.36 \\
    \bottomrule
  \end{tabularx}
\end{table}

\noindent\textbf{Share of low-resolution views.}
To examine whether training benefits from retaining both resolutions, \cref{tab:rho} varies the view probability $\rho$.
The mixed setting, $\rho=0.5$, performs best in every column, and the appendix shows the same trend with one-hot labels.
Without views, robust accuracy is 2.28 points lower under PGD-100 and 2.99 points lower under AutoAttack, whereas down-sampling every image lowers clean accuracy by 3.25 points, mostly on fine-grained datasets such as Food-101, Flowers-102, and Stanford Cars, by 10.7, 8.6, and 5.1~points.

\begin{table}[t]
  \centering
  \footnotesize
  \setlength{\tabcolsep}{3pt}
  \caption{\textbf{Teacher and student resolution.}
  A low-resolution student trains on views $\mathcal{D}(x)$ with $\rho=0.5$; a low-resolution teacher computes targets on $\mathcal{D}(x)$ instead of $x$.}
  \label{tab:res2x2}
  \begin{tabularx}{\columnwidth}{l@{\hspace{8pt}}L|YYYY}
    \toprule
    Teacher & Student & Clean & PGD-100 & CW & AA \\
    \midrule
    High & High & 61.49 & 46.48 & 41.95 & 41.82 \\
    Low  & High & 59.22 & 47.33 & 43.81 & 43.91 \\
    Low  & Low  & \bestscore{61.80} & 47.82 & 43.25 & 43.08 \\
    \rowcolor{ourrow}
    High & Low  & \bestscore{61.80} & \bestscore{48.76} & \bestscore{44.89} & \bestscore{44.81} \\
    \bottomrule
  \end{tabularx}
\end{table}

\noindent\textbf{Teacher and student resolution.}
To separate the roles of the two resolutions, \cref{tab:res2x2} chooses the teacher and student inputs independently.
With a full-resolution teacher, a low-resolution student raises PGD-100 and AutoAttack accuracy by 2.28 and 2.99 points at similar clean accuracy.
With a low-resolution student, the full-resolution teacher keeps clean accuracy and adds 0.94, 1.64, and 1.73 points under PGD-100, CW, and AutoAttack, whereas a low-resolution teacher with a full-resolution student loses 2.27 clean points and remains 0.90 points below \method under AutoAttack.
The decoupled setting, a full-resolution teacher with a low-resolution student, is best in all columns.

\begin{table}[t]
  \centering
  \footnotesize
  \setlength{\tabcolsep}{3pt}
  \caption{\textbf{Type of view transformation.}
  Only the transformation of the selected images differs from \method.}
  \label{tab:degrade}
  \begin{tabularx}{\columnwidth}{l|YYYY}
    \toprule
    Transformation & Clean & PGD-100 & CW & AA \\
    \midrule
    None ($\rho=0$) & 61.49 & 46.48 & 41.95 & 41.82 \\
    Bicubic, no anti-aliasing & 59.71 & 46.80 & 43.04 & 42.92 \\
    Grayscale only & 59.97 & 46.52 & 42.07 & 41.84 \\
    \rowcolor{ourrow}
    Down-sampling (\methodtab) & \bestscore{61.80} & \bestscore{48.76} & \bestscore{44.89} & \bestscore{44.81} \\
    \bottomrule
  \end{tabularx}
\end{table}

\noindent\textbf{Type of view transformation.}
To test whether the gains come from the low-frequency content of down-sampled views or from image degradation in general, \cref{tab:degrade} replaces down-sampling with bicubic down-sampling without anti-aliasing, which keeps aliased high frequencies and the 30\% grayscale conversion of \method, or with grayscale conversion alone.
Down-sampling gives the highest clean and robust accuracy.
Aliased bicubic down-sampling keeps only 1.10 of the 2.99-point AutoAttack gain over training without views, and grayscale conversion keeps almost none, suggesting that the gains come from clean low-frequency content rather than from image degradation in general.

\subsection{Further Analysis}
\label{sec:analysis}

\begin{figure}[t]
  \centering
  \includegraphics[width=\linewidth]{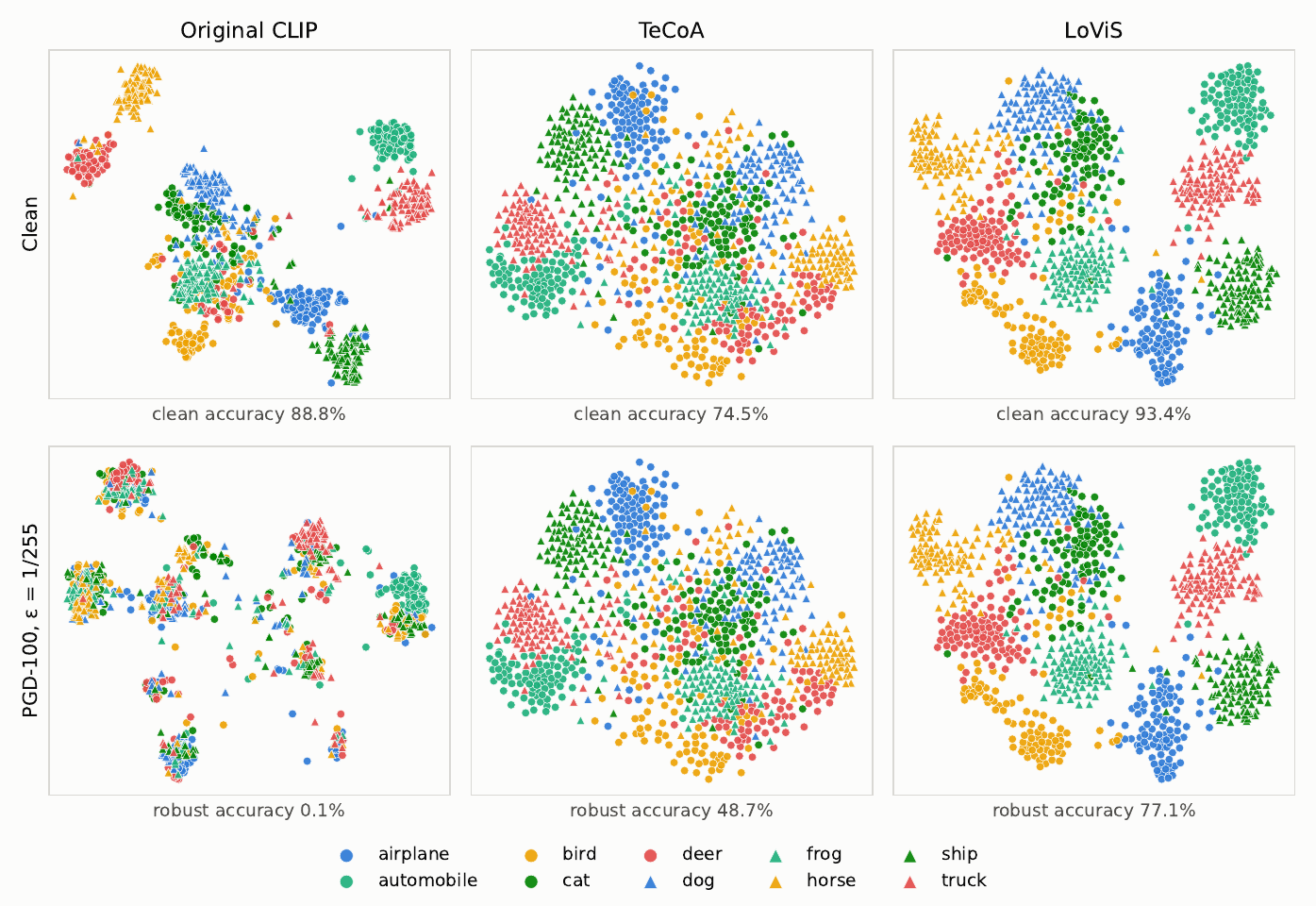}
  \caption{\textbf{t-SNE of CIFAR-10 image features.}
  100 test images per class on clean inputs (top) and under PGD-100 (bottom); accuracy is given below each panel.}
  \label{fig:tsne}
\end{figure}

\noindent\textbf{Feature space.}
To examine how adversarial training changes representations, \cref{fig:tsne} visualizes CIFAR-10 features with t-SNE~\cite{vandermaaten2008tsne}.
PGD-100 scatters the features of the original CLIP into mixed-class clusters and reduces its accuracy to 0.1\%.
Adversarial features of TeCoA and \method stay near their clean positions, and \method forms tighter and better-separated clusters, with 93.4\% clean and 77.1\% robust accuracy compared with 74.5\% and 48.7\% for TeCoA, indicating clearer class structure under perturbation.

\noindent\textbf{Additional results.}
The appendix reports per-dataset CW and AutoAttack results, 13 additional attacks, further ablations of views, word consistency, and consistency weights, and results with Tiny-ImageNet training and RN50$\times$4; across the 13 attacks, \method exceeds AGFT by 1.97 to 3.07~points.

\noindent\textbf{Training cost.}
Views add no attack gradient computations, and class and word targets share one teacher forward pass, so 100,000 training steps on one GPU take 4.6 hours for \method, 4.7 for AGFT, and 4.2 for TeCoA, and inference uses none of these components.

\section{Conclusion}
\label{sec:conclusion}

We presented \method, an adversarial fine-tuning method for robust zero-shot recognition with CLIP that decouples the two roles of resolution.
Low-resolution inputs benefit robustness learning, whereas reliable semantic targets require full-resolution inputs.
\method therefore learns robustness on low-resolution adversarial views and keeps the class and high-frequency-word distributions of the student consistent with those of the frozen CLIP on the full-resolution image.
On 14 datasets, it exceeds AGFT, reproduced in the same pipeline, by 2.80 and 2.38 robust points under PGD and CW, with 2.07 points higher clean accuracy.

{
    \small
    \bibliographystyle{ieeenat_fullname}
    \bibliography{main}
}

\clearpage
\raggedbottom
\renewcommand{\topfraction}{0.95}
\renewcommand{\bottomfraction}{0.9}
\renewcommand{\textfraction}{0.05}
\renewcommand{\floatpagefraction}{0.9}
\setcounter{table}{0}
\renewcommand{\thetable}{S\arabic{table}}
\appendix
\twocolumn[{%
  \centering
  {\Large\textbf{Supplementary Material}\\[1.0em]}
  \footnotesize
  \setlength{\tabcolsep}{2.0pt}
  \captionof{table}{\textbf{Per-dataset robust accuracy (\%) under CW and AutoAttack.}
  Robust accuracy is measured under $\ell_\infty$ perturbations of radius $\epsilon=1/255$, and Avg.\ is the mean over 14 datasets.
  CW uses the margin loss~\cite{carlini2017cw} in place of cross-entropy in PGD-100, with 100 steps of size $1/255$.
  AA uses APGD-CE and APGD-DLR, while AA-T uses APGD-CE and APGD-T.}
  \label{tab:supp:perdataset}
  \begin{tabularx}{\textwidth}{lLYYYYYYYYYYYYYYY}
    \toprule
    Attack & Method & Cal101 & Cal256 & C10 & C100 & DTD & ESAT & FGVC & Flow. & Food & IN & Pets & Cars & STL & SUN & \textbf{Avg.} \\
    \midrule
     & AGFT & \bestscore{75.46} & \bestscore{66.51} & 60.80 & 34.40 & 20.74 & 12.07 & \bestscore{4.50} & \bestscore{27.97} & \bestscore{39.52} & \bestscore{42.90} & 68.66 & \bestscore{21.89} & 86.50 & \bestscore{33.20} & 42.51 \\
    \rowcolor{ourrow}
    \cellcolor{white}\multirow{-2}{*}{CW}
     & \methodtab & 75.00 & 66.48 & \bestscore{76.10} & \bestscore{53.60} & \bestscore{21.81} & \bestscore{12.74} & 3.90 & 26.50 & 38.02 & 42.88 & \bestscore{69.48} & 21.39 & \bestscore{88.25} & 32.30 & \bestscore{44.89} \\
    \midrule
     & AGFT & 73.80 & \bestscore{65.40} & 60.80 & 33.00 & 20.74 & 12.60 & \bestscore{3.90} & \bestscore{26.80} & 38.00 & \bestscore{42.40} & 67.85 & 20.60 & 85.20 & \bestscore{31.80} & 41.64 \\
    \rowcolor{ourrow}
    \cellcolor{white}\multirow{-2}{*}{AA-T}
     & \methodtab & \bestscore{74.80} & 64.40 & \bestscore{78.40} & \bestscore{50.60} & \bestscore{21.81} & \bestscore{13.20} & 3.60 & 24.80 & \bestscore{38.40} & \bestscore{42.40} & \bestscore{68.94} & \bestscore{21.00} & \bestscore{87.20} & 30.60 & \bestscore{44.30} \\
    \midrule
     & AGFT & 74.60 & \bestscore{65.60} & 61.40 & 34.20 & 20.74 & 12.80 & \bestscore{4.20} & \bestscore{27.80} & 39.20 & \bestscore{43.00} & 67.85 & 21.40 & 85.20 & \bestscore{32.40} & 42.17 \\
    \rowcolor{ourrow}
    \cellcolor{white}\multirow{-2}{*}{AA}
     & \methodtab & \bestscore{75.60} & 64.40 & \bestscore{78.40} & \bestscore{51.80} & \bestscore{21.81} & \bestscore{13.40} & 3.90 & 25.60 & \bestscore{39.80} & \bestscore{43.00} & \bestscore{69.21} & \bestscore{22.00} & \bestscore{87.20} & 31.20 & \bestscore{44.81} \\
    \bottomrule
  \end{tabularx}
  \vspace{1.2em}
}]

\noindent In this appendix, we conduct additional experiments to further examine the robustness gains of \method, analyze its design choices, and test whether it transfers to other training data and backbones.
\begin{itemize}
  \setlength{\itemsep}{1pt}\setlength{\parskip}{0pt}
  \item We report per-dataset accuracy under CW and AutoAttack in \cref{tab:supp:perdataset} and find that the largest gains over AGFT occur on CIFAR-10 and CIFAR-100, the same datasets that benefit most from low-resolution views in \cref{fig:perdomain}.
  \item We evaluate \method under 13 additional attacks in \cref{tab:attacks}, including momentum-based, input-transformation, and targeted attacks. \method outperforms AGFT under every attack, showing that its robustness is not tied to the PGD attack used for training.
  \item We vary the share of low-resolution views under one-hot labels in \cref{tab:supp:rho_onehot}. Mixing both resolutions again performs best, so the benefit of mixed-resolution training holds without teacher targets.
  \item We remove the word loss or sharpen the teacher's word distribution in \cref{tab:supp:words}. Both changes lower clean and robust accuracy, indicating that soft word distributions preserve semantic relationships beyond the ImageNet classes.
  \item We replace the fixed consistency weights with per-image weights based on teacher uncertainty in \cref{tab:supp:kd}. Robust accuracy changes little, suggesting that the gains come from full-resolution targets and low-resolution views rather than from reweighting.
  \item We train \method on the smaller Tiny-ImageNet following the setup of TGA-ZSR in \cref{tab:tiny}, where it achieves higher clean accuracy and substantially higher robust accuracy than the public TGA-ZSR model.
  \item We apply \method to the convolutional CLIP RN50$\times$4 in \cref{tab:supp:rn50}, where it improves both clean and robust accuracy over AGFT, showing that resolution decoupling is not specific to vision transformers.
  \item We list the hyperparameters of the main ViT-B/32 model in \cref{tab:supp:hparams} to facilitate reproduction.
\end{itemize}

\section{Additional Results}
\label{sec:supp:results}

\noindent\textbf{Per-dataset robustness.}
To identify where the robustness gains are largest, \cref{tab:supp:perdataset} reports accuracy on each dataset under CW and AutoAttack.
Compared with AGFT, \method improves average robust accuracy by 2.38, 2.66, and 2.64 percentage points under CW, AA-T, and AA, respectively.
The largest CW gains occur on CIFAR-10 and CIFAR-100, at 15.3 and 19.2 points, respectively.
These two datasets also benefit most from low-resolution views in \cref{fig:perdomain}.
The agreement between the two comparisons suggests that low-resolution training views are particularly useful for improving robustness on low-resolution inputs.

\noindent\textbf{Different attack strategies.}
To test whether the gains extend beyond the PGD configuration used for training, we evaluate \method under 13 attacks from torchattacks~\cite{kim2020torchattacks}, covering momentum-based attacks, attacks with input transformations, and targeted variants.
As shown in \cref{tab:attacks}, \method exceeds AGFT by 2.32 to 3.07 percentage points under untargeted attacks and by 1.97 to 2.55 points under targeted attacks.
The gains across these settings show that the robustness learned during training carries over to several ways of constructing perturbations.

\begin{table}[H]
  \centering
  \footnotesize
  \setlength{\tabcolsep}{2.5pt}
  \caption{\textbf{Robust accuracy (\%) under additional attacks.}
  Each attack uses 20 steps of size $1/255$.
  The suffix -T denotes a targeted attack with a randomly selected target class, and PGD-T (LL) targets the least-likely class.}
  \label{tab:attacks}
  \begin{tabularx}{\columnwidth}{l|YY|l|YY}
    \toprule
    Attack & AGFT & \methodtab & Attack & AGFT & \methodtab \\
    \midrule
    PGD~\cite{madry2018pgd} & 46.12 & \bestscore{49.14} & PGD-T & 57.99 & \bestscore{60.35} \\
    MI~\cite{dong2018mifgsm} & 46.06 & \bestscore{49.13} & PGD-T (LL) & 58.63 & \bestscore{60.69} \\
    DI~\cite{xie2019di} & 50.98 & \bestscore{53.30} & MI-T & 58.03 & \bestscore{60.12} \\
    TI~\cite{dong2019ti} & 49.68 & \bestscore{52.19} & DI-T & 58.86 & \bestscore{60.83} \\
    NI~\cite{lin2020nifgsm} & 54.86 & \bestscore{57.23} & TI-T & 58.92 & \bestscore{61.47} \\
    PI~\cite{gao2020pi} & 46.13 & \bestscore{49.19} & NI-T & 59.42 & \bestscore{61.91} \\
    PI++~\cite{gao2020piplus} & 46.57 & \bestscore{49.52} & & & \\
    \bottomrule
  \end{tabularx}
\end{table}

\noindent\textbf{Low-resolution views with one-hot labels.}
To test whether mixed-resolution training also helps under one-hot supervision, we vary the probability $\rho$ of using a low-resolution view while keeping the labels fixed.
In \cref{tab:supp:rho_onehot}, $\rho=0.5$ gives the highest accuracy in every column.
Compared with training exclusively on full-resolution images ($\rho=0$), the mixed setting improves clean accuracy and AA robust accuracy by 3.62 and 5.41 percentage points, respectively.
Compared with using low-resolution views for every image ($\rho=1$), it improves the same metrics by 2.27 and 0.73 points.
The results agree with the teacher-supervised comparison in \cref{tab:rho}, showing that mixing the two resolutions helps preserve clean recognition while improving robustness under both supervision types.

\begin{table}[H]
  \centering
  \footnotesize
  \setlength{\tabcolsep}{3pt}
  \caption{\textbf{Share of low-resolution views with one-hot labels.}
  The probability $\rho$ determines whether a training image is replaced by its low-resolution view.
  PGD-s is PGD-100 with a step size of $0.25/255$.}
  \label{tab:supp:rho_onehot}
  \begin{tabularx}{\columnwidth}{c|YYYYY}
    \toprule
    $\rho$ & Clean & PGD-100 & PGD-s & CW & AA \\
    \midrule
    0 & 49.82 & 35.47 & 35.47 & 35.35 & 35.04 \\
    0.5 & \bestscore{53.44} & \bestscore{40.85} & \bestscore{40.85} & \bestscore{40.53} & \bestscore{40.45} \\
    1 & 51.17 & 40.08 & 40.09 & 39.56 & 39.72 \\
    \bottomrule
  \end{tabularx}
\end{table}

\noindent\textbf{Word consistency.}
\Cref{tab:supp:words} isolates the contribution of word supervision by removing the word loss or varying the logit scale $\tau_w$ of the teacher's word distribution.
Removing the word loss reduces clean accuracy by 0.82 percentage points and robust accuracy by 0.22 to 0.42 points.
Increasing $\tau_w$ from 50 to 72 sharpens the distribution and lowers accuracy by 0.99 to 1.17 points across the reported metrics.
These results suggest that supervision beyond the ImageNet classes helps retain broader semantic relationships, and that these relationships are better preserved with the softer word distribution.
With low-resolution views and both consistency terms, \method reaches 44.30\% under standard AutoAttack (AA-S), 2.64 points above AGFT.

\begin{table}[H]
  \centering
  \footnotesize
  \setlength{\tabcolsep}{2pt}
  \caption{\textbf{Word consistency.}
  All settings except AGFT use class consistency and low-resolution views.
  AA-S denotes standard AutoAttack with APGD-CE, APGD-T, FAB-T, and Square.}
  \label{tab:supp:words}
  \begin{tabularx}{\columnwidth}{l|YYYYY}
    \toprule
    Word consistency & Clean & PGD-100 & CW & AA & AA-S \\
    \midrule
    None & 60.98 & 48.34 & 44.58 & 44.59 & 44.07 \\
    $\tau_w=72$ & 60.81 & 47.72 & 43.77 & 43.66 & 43.13 \\
    \rowcolor{ourrow}
    $\tau_w=50$ (\methodtab) & \bestscore{61.80} & \bestscore{48.76} & \bestscore{44.89} & \bestscore{44.81} & \bestscore{44.30} \\
    \midrule
    AGFT & 59.73 & 45.96 & 42.51 & 42.17 & 41.66 \\
    \bottomrule
  \end{tabularx}
\end{table}

\noindent\textbf{Adaptive consistency weights.}
To test whether adjusting supervision strength to teacher confidence improves performance, \cref{tab:supp:kd} compares fixed, entropy-based, and learned weights for the class loss $\Lcal_{\mathrm{cls}}$ and word loss $\Lcal_{\mathrm{word}}$.
We measure teacher uncertainty by the normalized entropy $u\in[0,1]$, obtained by dividing the entropy of the teacher distribution by $\log K$, where $K$ is the number of classes or words.
The mean normalized entropy is 0.75 for class distributions and 0.95 for word distributions.
The entropy-based weight $(1-u)^{-1}$ gives greater weight to images with more uncertain teacher predictions.
The learned weight $\exp(-au-b)$ fits scalars $a$ and $b$ for each loss during training.
Both schemes normalize the weights to have a mean of 1 within each batch.

The two adaptive schemes change clean accuracy by +0.64 and +0.24 percentage points and robust accuracy by at most 0.21 points, and fixed weights give the highest CW, AA, and AA-S accuracy.
Per-image weighting thus has little effect on robustness, which rests on the full-resolution targets and low-resolution views.

\begin{table}[H]
  \centering
  \footnotesize
  \setlength{\tabcolsep}{2pt}
  \caption{\textbf{Adaptive consistency weights.}
  Per-image weights depend on the teacher's uncertainty on each image and are normalized to have a mean of 1 within each batch.}
  \label{tab:supp:kd}
  \begin{tabularx}{\columnwidth}{l|YYYYY}
    \toprule
    Weights & Clean & PGD-100 & CW & AA & AA-S \\
    \midrule
    \rowcolor{ourrow}
    Fixed (\methodtab) & 61.80 & 48.76 & \bestscore{44.89} & \bestscore{44.81} & \bestscore{44.30} \\
    Entropy & \bestscore{62.44} & \bestscore{48.94} & 44.71 & 44.68 & 44.09 \\
    Learned & 62.04 & 48.90 & 44.88 & 44.74 & 44.26 \\
    \bottomrule
  \end{tabularx}
\end{table}

\noindent\textbf{Smaller source dataset.}
Following the Tiny-ImageNet setup of TGA-ZSR~\cite{yu2024tga}, we train \method for 10 epochs on 100,000 images from 200 classes~\cite{le2015tinyimagenet} and adapt several training settings to the smaller dataset.
In \cref{tab:tiny}, \method reaches 56.68\% average clean accuracy across 15 datasets, higher than the 56.31\% of the public TGA-ZSR model.
Under PGD-100, CW, and AA, \method achieves 39.10\%, 35.19\%, and 34.45\%, compared with 3.65\%, 4.34\%, and 1.72\% for the public model.
In this setting, \method achieves higher clean accuracy and substantially higher robust accuracy under all three attacks.

\begin{table}[H]
  \centering
  \footnotesize
  \setlength{\tabcolsep}{4pt}
  \caption{\textbf{Training on Tiny-ImageNet.}
  Accuracy (\%) is averaged over 15 datasets, including Tiny-ImageNet.
  TGA-ZSR is evaluated using its public weights~\cite{yu2024tga}.
  PGD-100 and CW use a step size of $0.25/255$.}
  \label{tab:tiny}
  \begin{tabularx}{\columnwidth}{l|Y|YYY}
    \toprule
    Method & Clean & PGD-100 & CW & AA \\
    \midrule
    TGA-ZSR & 56.31 & 3.65 & 4.34 & 1.72 \\
    \rowcolor{ourrow}
    \methodtab & \bestscore{56.68} & \bestscore{39.10} & \bestscore{35.19} & \bestscore{34.45} \\
    \bottomrule
  \end{tabularx}
\end{table}

\noindent\textbf{Convolutional backbone.}
To test whether resolution decoupling also helps a convolutional encoder, we compare \method with AGFT on CLIP RN50$\times$4.
\Cref{tab:supp:rn50} shows that \method improves clean accuracy by 4.02 percentage points and robust accuracy under PGD-100, CW, and AA by 2.80, 1.36, and 1.01 points, respectively.
As with ViT-B/32, the largest AA gains occur on CIFAR-10 and CIFAR-100, at 25.8 and 11.0 points.
Low-resolution views paired with full-resolution teacher targets therefore improve both clean and robust accuracy on a convolutional encoder as well.

\begin{table}[H]
  \centering
  \footnotesize
  \setlength{\tabcolsep}{3pt}
  \caption{\textbf{RN50$\times$4 backbone.}
  Both methods train for one epoch on ImageNet and keep batch normalization in evaluation mode using the pretrained statistics.}
  \label{tab:supp:rn50}
  \begin{tabularx}{\columnwidth}{l|YYYYY}
    \toprule
    Method & Clean & PGD-100 & PGD-s & CW & AA \\
    \midrule
    AGFT & 48.86 & 31.94 & 31.37 & 28.96 & 27.87 \\
    \rowcolor{ourrow}
    \methodtab & \bestscore{52.88} & \bestscore{34.74} & \bestscore{33.87} & \bestscore{30.32} & \bestscore{28.88} \\
    \bottomrule
  \end{tabularx}
\end{table}

\FloatBarrier
\section{Implementation Details}
\label{sec:supp:impl}

\begin{table}[H]
  \centering
  \caption{\textbf{Hyperparameters of \method.}
  Settings for the ViT-B/32 model fine-tuned on ImageNet in \cref{sec:experiments}.}
  \label{tab:supp:hparams}
  \small
  \setlength{\tabcolsep}{4pt}
  \resizebox{\linewidth}{!}{%
  \begin{tabular}{ll}
    \toprule
    \textbf{Item} & \textbf{Value} \\
    \midrule
    Backbone & OpenAI CLIP ViT-B/32 with a trainable image encoder and a frozen text encoder \\
    Source data & ImageNet-1K training set without image labels \\
    Class prompt & ``This is a photo of a \{class\}'' \\
    High-frequency words & 5,000 words with prototypes averaged over 8 prompt templates \\
    Logit scales & Teacher: $\tau_0=50$ for classes and $\tau_w=50$ for words. Student: $s=180$ \\
    Optimizer & AdamW with learning rate $10^{-5}$, weight decay $10^{-4}$, batch size 128, and BF16 autocast \\
    Schedule & 100,000 steps (10 epochs) with 500 warm-up steps and cosine decay \\
    Low-resolution views & $\rho=0.5$, side length in $\{32,48,64,96,128\}$, and grayscale probability 0.3 \\
    Training radius & $\etr=1/255$ \\
    Training attack & Two-step PGD with step size $\etr$ and a uniform random start in the $\ell_\infty$ ball of radius $\etr$ \\
    Targets & Teacher distributions on the full-resolution image \\
    Loss weights & $1$ for $\Lcal_{\mathrm{cls}}$ and $\lambda=1$ for $\Lcal_{\mathrm{word}}$ \\
    \bottomrule
  \end{tabular}}
\end{table}

\Cref{tab:supp:hparams} lists the hyperparameters used to fine-tune CLIP ViT-B/32 on ImageNet.

\end{document}